\PassOptionsToPackage{table}{xcolor}
\documentclass[letterpaper]{article} 
\usepackage[preprint]{aaai2027}  
\usepackage[hyphens]{url}  
\usepackage{graphicx} 
\usepackage{natbib}  
\usepackage{caption} 
\usepackage{algorithm}
\usepackage{algorithmic}
\usepackage{multirow}

\usepackage{newfloat}
\usepackage{listings}
\DeclareCaptionStyle{ruled}{labelfont=normalfont,labelsep=colon,strut=off} 
\floatstyle{ruled}
\newfloat{listing}{tb}{lst}{}
\floatname{listing}{Listing}

\usepackage{booktabs}
\usepackage{amssymb}
\usepackage{pifont}
\newcommand{\xmark}{\ding{55}}
\usepackage{amsmath}

\title{GRICE: Speaker-Centered Context Construction and Integration for Participant Grounding in Multimodal Social Interaction}
\author{
	Shuhuan Chen\textsuperscript{\rm 1,3}, Xiangyu Zhu\textsuperscript{\rm 2,4}, Weisong Zhao\textsuperscript{\rm 5}, Siran Peng\textsuperscript{\rm 2,4}, Tianshuo Zhang\textsuperscript{\rm 2,4},\\Haoyuan Zhang\textsuperscript{\rm 2,4}, Haichao Shi\textsuperscript{\rm 1}, Xiao-Yu Zhang\corresponding\textsuperscript{\rm 1}\\
}
\affiliations{
	\textsuperscript{\rm 1}IIE, CAS
	\textsuperscript{\rm 2}CBSR\&MAIS, CASIA
	\textsuperscript{\rm 3}SCS, UCAS
	\textsuperscript{\rm 4}SAI, UCAS
	\textsuperscript{\rm 5}Sangfor Technologies\\
	\{chenshuhuan, zhangxiaoyu\}@iie.ac.cn, xiangyu.zhu@ia.ac.cn
}

\begin{document}

\maketitle

\begin{abstract}
For an AI system to participate effectively in a multiparty interaction, it must determine who is communicating with whom and which participant an utterance refers to. Existing approaches expose a unified predictor to heterogeneous social cues, leaving their influence on participant grounding largely implicit. This raises a central question: \emph{once social evidence has been observed and attributed, how should the functional roles of different signals in participant grounding be represented and integrated?} Motivated by theories of communicative inference in which available information can contribute differently to the same referential decision, we propose \textbf{GRICE}, a structured speaker-centered framework for multimodal participant grounding. Its Speaker-Centered Context Potential organizes noisy, temporally distributed speaker-related interactions into a normalized candidate-level context potential. Sensitivity-Guided Referential Integration then incorporates this potential as a task-calibrated correction to VLM candidate log-odds, with a jointly learned nonnegative sensitivity controlling its influence. This discriminative rule makes the contributions of multimodal content and interaction context explicit without assuming disjoint observations or a generative factorization. Across MMSI and OnlineMMSI, GRICE improves its matched backbone in all 36 evaluated settings. Controlled analyses link these gains to speaker-centered context construction and learned candidate-space integration rather than to simply adding social cues to the input.
\end{abstract}


\section{Introduction}
\label{sec:intro}
\begin{figure}[t]
	\centering
	\includegraphics[width=0.95\columnwidth]{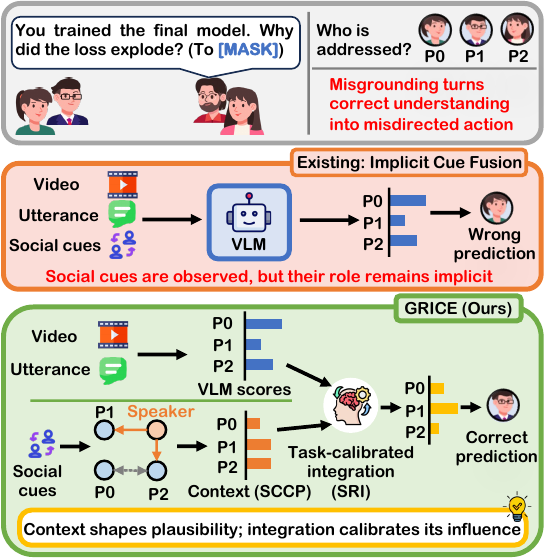}
	\caption{Motivation of GRICE. Speaker-centered context shapes candidate plausibility, while task-calibrated integration learns how strongly it should influence VLM grounding.}
	\label{fig:teaser}
\end{figure}
Vision-Language Models~(VLMs) are moving beyond passive perception toward systems that must understand and respond within ongoing human interactions~\cite{lei-etal-2018-tvqa,lei-etal-2020-tvqa,lee2024socialaisurveyunderstanding,Zhang_2026_CVPR,10445007,Li_2025_CVPR,Jiang_2025_CVPR,Liu_2026_CVPR}. In multiparty settings, this requires not only recognizing who is present and what is said, but also determining who says what to whom. A grounding error can route a response to the wrong person, associate an utterance with the wrong identity, or update the state of an unintended participant even when the scene and dialogue are otherwise understood correctly. Reliable participant grounding is therefore relevant to socially aware AI assistants operating in meetings, group conversations, and human-robot interactions, where multimodal information and subsequent actions must remain associated with the intended individual~\cite{NEURIPS2024_4eb8e997,10.1145/3712286,Amraee_2026_CVPR}. Multimodal Social Interaction (MMSI) provides a controlled diagnostic of this ability through Speaking Target Identification~(STI), Pronoun Coreference Resolution~(PCR), and Mentioned Player Prediction~(MPP), which identify an utterance's addressee, pronoun referent, and mentioned participant, respectively~\cite{Lee_2024_CVPR}. Although their query forms differ, all three require visual-language grounding in a conversation's evolving participant structure.

Recent studies have improved important prerequisites for MMSI, including access to interaction history, identity attribution from raw multimodal inputs, and speaker-consistent visual-linguistic alignment~\cite{li2026towards,Li_2026_CVPR,Ouyang_2026_CVPR}. Broader visual social-understanding research has advanced conversation modeling, participant-relation reasoning, and video-level social-state understanding~\cite{Han_2023_ICCV,liu-etal-2024-interintent,NEURIPS2024_04768210,ong2026human}. Together, these developments make social evidence increasingly observable and better aligned with participant identities. They do not, however, determine how each cue should affect the grounding decision. For example, gaze can be strongly diagnostic for STI, while the same observation may provide only contextual support for PCR or MPP and may concern participants unrelated to the current speaker. Treating all cues as undifferentiated input leaves this structure to be discovered implicitly. This leads to a central question for participant grounding: \emph{once social evidence has been observed and attributed, how should the functional roles of different signals be represented explicitly and integrated into a learned grounding decision?}

Work on common ground and pragmatic reference suggests that information makes different functional contributions to the same referential decision~\cite{doi:10.1126/science.1218633,goodman2016pragmatic}. \cite{bohn2021young} show that common ground and utterance information jointly guide reference interpretation, but their controlled setting treats context as given. Dynamic multiparty video poses the complementary challenge of estimating task-relevant context from noisy, temporally distributed, speaker-relative interactions. This requires a structured candidate-space representation of context and learned calibration of its contribution to VLM grounding without assuming disjoint observations.

Building on this insight, we propose \textbf{GRICE}, a structured candidate-space framework that operationalizes role-sensitive information integration in dynamic multiparty video. As illustrated in Fig.~\ref{fig:teaser}, GRICE represents speaker-related interaction history as candidate-level context and learns how it reshapes the VLM grounding decision. Its \textbf{Speaker-Centered Context Potential}~(\textbf{SCCP}) organizes noisy, temporally distributed interactions around the current speaker and maps the selected relations and observable mentions to a normalized context potential over candidates. This construction filters third-party interactions and models candidate plausibility for the current speaker without serving as a stand-alone predictor. \textbf{Sensitivity-Guided Referential Integration}~(\textbf{SRI}) incorporates this potential as a task-calibrated correction to VLM candidate log-odds, with a jointly learned nonnegative sensitivity controlling its influence. Together, SCCP and SRI form a single trainable decision model that keeps contextual and content-conditioned contributions explicit without requiring disjoint observations or post-hoc score fusion. Experiments on MMSI and OnlineMMSI across three tasks, two data sources, and diverse VLM backbones show improvements over the matched backbone baselines in all 36 evaluated settings. Controlled analyses further link these gains to speaker-centering, context construction, and learned candidate-space integration rather than to merely adding gaze cues to the input. Our contributions are summarized as follows:
\begin{itemize}
	\item We introduce a theory-motivated formulation of participant grounding in which multimodal content and speaker-related context make functionally distinct contributions within a shared candidate-space decision.
	\item We propose \textbf{GRICE}, a unified candidate-space framework in which SCCP organizes dynamic speaker-related interactions into a normalized context potential, while SRI integrates it with VLM candidate log-odds through task calibration learned jointly with VLM adaptation.
	\item Extensive experiments across tasks, data sources, and VLM backbones demonstrate consistent gains, while controlled analyses validate the roles of speaker-centering, context construction, and integration.
\end{itemize}

\section{Related Work}
\subsection{Multimodal Social Interaction}
Multimodal social understanding requires models to interpret not only actions and dialogue, but also how information relates to specific people in dynamic multiparty interactions. Prior work captures the diversity of these interactions through open-ended descriptions of participant relations and benchmarks for nonverbal behavior understanding~\cite{Alper_2023_ICCV,NEURIPS2025_cf768b0b,Wan_Wu_Wang_Mao_Jaques_2025,ong2026human}. MMSI operationalizes this challenge through Speaking Target Identification, Pronoun Coreference Resolution, and Mentioned Player Prediction, evaluating addressee identification, pronoun resolution, and participant mention recovery, respectively~\cite{Lee_2024_CVPR}. Together, these tasks test whether a model can maintain consistent participant identities as communicative roles and references evolve, providing a focused diagnostic of identity-aware multimodal reasoning in multiparty video. OnlineMMSI extends these tasks to causal reasoning from historical information~\cite{li2026towards}, while Omni-MMSI broadens the setting to identity-attributed perception from raw multimodal inputs~\cite{Li_2026_CVPR}. Multi-speaker attention alignment further improves utterance-to-participant visual correspondence~\cite{Ouyang_2026_CVPR}. Together, these developments trace a clear progression from task definition to online, full-modality, and participant-aware modeling, reflecting growing interest in reliable participant grounding for multiparty understanding.

\begin{figure*}[t]
	\centering
	\includegraphics[width=\textwidth]{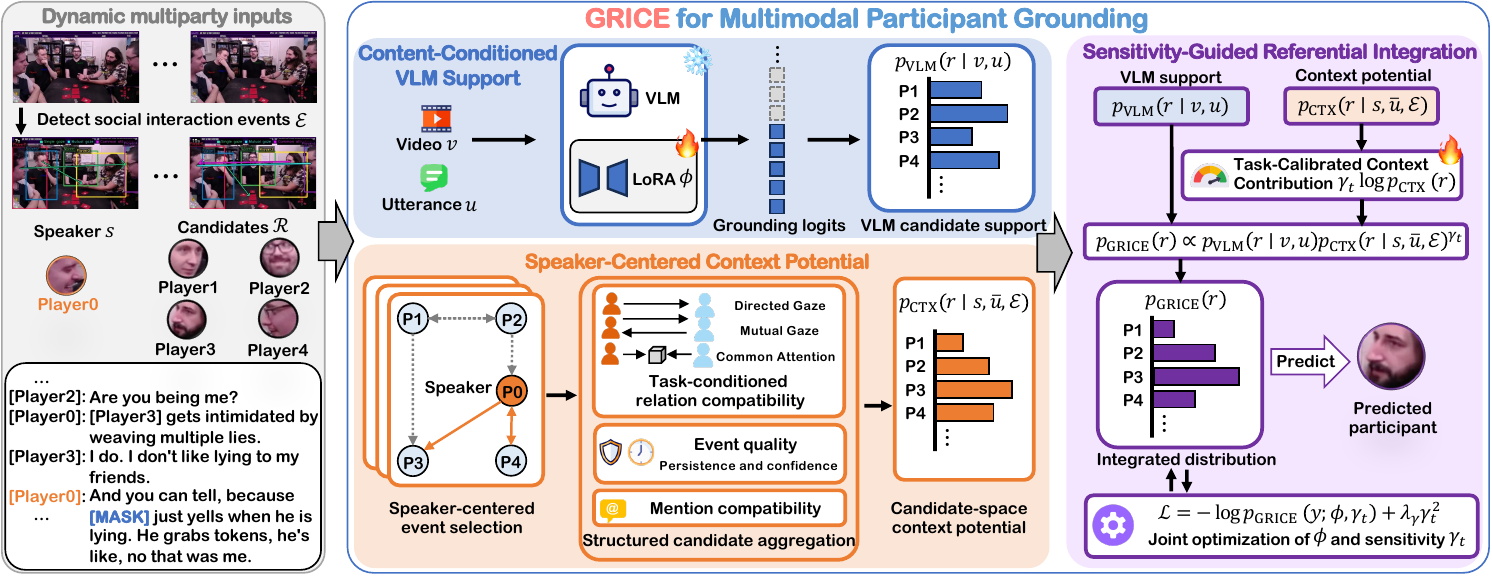}
	\caption{Overview of GRICE. The VLM produces content-conditioned candidate support, SCCP constructs speaker-centered context from observed interactions, and SRI learns their task-dependent integration in the shared candidate space.}
	\label{fig:method}
\end{figure*}
\subsection{Social Interaction Modeling in Multiparty Video}
Recent work has substantially improved how social interactions are perceived and represented in multiparty scenes. One line of research models joint attention and multi-person gaze, progressing from shared-focus estimation to temporally evolving attention relations among participants~\cite{Nakatani_2023_ICCV,NEURIPS2025_98530736,NEURIPS2024_1caf09c9}. Another line moves beyond locating attention toward understanding its semantic and behavioral meaning, including what a person attends to and how gestures relate different participants~\cite{NEURIPS2024_dbeb7e62,Cao_2025_CVPR,kim2026grasplearninggroundsocial}. Social signals have also been incorporated into VLM learning, where gaze-based supervision guides visual attention for broader video understanding~\cite{10.1007/978-3-031-72946-1_14,NEURIPS2025_ef72fa65}. Together, these studies make interaction evidence increasingly observable, temporally organized, and semantically informative. They demonstrate the value of social cues as prediction targets, visual representations, and auxiliary supervision, but largely leave implicit how such cues should influence the decision over participant identities. GRICE addresses this complementary question by organizing speaker-related interactions into candidate-level contextual support and learning how this support should reshape VLM candidate log-odds across grounding tasks within a shared candidate space.

\subsection{Context Modeling for Participant Grounding}
Common ground describes information that interlocutors treat as shared when interpreting one another's references~\cite{stalnaker2002common,monroe-etal-2017-colors,pmlr-v80-rabinowitz18a}. Pragmatic models show how contextual expectations can interact with utterance meaning during reference resolution~\cite{doi:10.1126/science.1218633,goodman2016pragmatic}. Bohn et al. further show how available information can occupy different functional roles within an integrated social inference~\cite{bohn2021young}. Their controlled model takes conversational context as an input rather than estimating it from dynamic multimodal observations. GRICE addresses the challenge of constructing speaker-centered contextual support from dynamic interactions and integrating it with a trainable VLM. The theory motivates role-sensitive integration, while SCCP and SRI extend this principle through structured candidate-space context construction and task-calibrated integration for multiparty video.

\section{Method}
\label{sec:method}
Given a video segment $v$ and its utterance sequence $u=\{u_i\}_{i=1}^{N}$, let $\bar{u}\in u$ denote the target utterance spoken by participant $s$, with the queried reference masked. Participant grounding selects the correct participant $r$ from a candidate set $\mathcal{R}$. We use $\mathcal{E}$ to denote the interaction events observed around $\bar{u}$. Existing approaches commonly absorb the available information into a unified multimodal predictor $\mathcal{F}$,
\begin{equation}
	\hat{r}=\arg\max_{r\in\mathcal{R}}p_{\mathcal{F}}(r\mid v,u,\mathcal{E}),
\end{equation}
which leaves the contribution of interaction context unspecified. GRICE introduces a role-sensitive, log-linear decision rule over the same candidate set,
\begin{equation}
	p_{\mathrm{GRICE}}(r)\propto p_{\mathrm{VLM}}(r\mid v,u)p_{\mathrm{CTX}}(r\mid s,\bar{u},\mathcal{E})^{\gamma_t},
	\label{eq:grice_rule}
\end{equation}
where $p_{\mathrm{VLM}}$ provides content-conditioned support for each candidate, $p_{\mathrm{CTX}}$ represents a normalized speaker-centered context potential over this candidate set, and $\gamma_t$ calibrates its contribution for task $t$. Because the terms differ functionally in grounding rather than in their observation sources, they may draw on overlapping multimodal observations. As summarized in Fig.~\ref{fig:method}, Eq.~\ref{eq:grice_rule} defines a discriminative log-linear decision rule that makes their candidate-level contributions explicit without assuming a generative factorization or conditional independence. Drawing on the role-sensitive account of~\cite{bohn2021young}, GRICE introduces structured candidate-space context construction and task-calibrated integration for dynamic multiparty video. SCCP constructs the context potential from temporally distributed speaker-related interactions and mentions in the shared candidate space, while SRI learns its task-specific influence jointly with the VLM adaptation parameters $\phi$.

\subsection{Speaker-Centered Context Potential}
\label{sec:sccp}
Interaction context is speaker-relative because the same event may be relevant to one participant's utterance and incidental to another's. SCCP uses gaze relations and unmasked participant mentions to construct a task-relevant context potential without equating these signals with common ground. We focus on gaze because it provides dense, person-specific evidence of attention without overt actions~\cite{Yu_2020_CVPR,Zhang_2022_CVPR}. Directed gaze, mutual gaze, and common attention capture asymmetric attention, reciprocal engagement, and shared focus, respectively. Their implications vary across STI, PCR, and MPP, so SCCP maps them to task-conditioned candidate support rather than universal answer cues. It retains only events connecting candidate $r$ with the target speaker $s$:
\begin{equation}
	\mathcal{E}_s(r)=\left\{e\in\mathcal{E}\mid\delta(e;s,r)=1\right\},
	\label{eq:speaker_selection}
\end{equation}
where $\delta(e;s,r)$ respects the roles in each relation. Directed gaze requires $s$ to be the looker and $r$ the target, while mutual gaze and common attention connect the corresponding participant pair. This operation removes third-party events before candidate aggregation. SCCP then computes
\begin{equation}
	A_t(r)=\beta_m\mathbb{I}\!\left(r\in\mathcal{M}(\bar{u})\right)+\sum_{e\in\mathcal{E}_s(r)}\left[\rho_t(k_e)+q(e)\right],
	\label{eq:sccp_score}
\end{equation}
where $\rho_t(k_e)$ denotes the task-conditioned compatibility of relation type $k_e$, and $\mathcal{M}(\bar{u})$ contains observable, unmasked player mentions. Each mentioned candidate receives a single contribution, which remains available when no valid interaction event is detected. Before aggregation, events are filtered by temporal persistence and detection confidence. For each retained event,
\begin{equation}
	q(e)=\beta_d d_e+c_e
\end{equation}
summarizes its duration $d_e$ and visual confidence $c_e$. Filtering removes brief or uncertain detections, while $q(e)$ differentiates the reliability of retained events. Relation scores and temperature are fixed across datasets and backbones, yielding a shared SCCP construction; their influence on the final decision is learned through SRI jointly with VLM adaptation. Further implementation details are provided in the Supplementary Material. The candidate scores are normalized as
\begin{equation}
	\begin{aligned}
		\widetilde{p}_{\mathrm{CTX}}(r)
		&=
		\frac{\exp\!\left(A_t(r)/\tau\right)}
		{\sum_{r'\in\mathcal{R}}
			\exp\!\left(A_t(r')/\tau\right)},\\
		p_{\mathrm{CTX}}(r\mid s,\bar{u},\mathcal{E})
		&=
		\begin{cases}
			\widetilde{p}_{\mathrm{CTX}}(r), & \chi_s=1,\\
			|\mathcal{R}|^{-1}, & \chi_s=0.
		\end{cases}
	\end{aligned}
	\label{eq:sccp_context}
\end{equation}
where $\mathcal{E}_s=\bigcup_{r\in\mathcal{R}}\mathcal{E}_s(r)$, $\tau$ controls concentration, and $\chi_s=1$ if the speaker is known and either $\mathcal{E}_s\neq\varnothing$ or $\mathcal{M}(\bar{u})\neq\varnothing$; otherwise, $\chi_s=0$. Thus, mentions alone can define a candidate-dependent potential, whereas a uniform fallback is used when neither source is available or the speaker is unresolved. When $\chi_s=1$, for any candidates $r$ and $r'$,
\begin{equation}
	\log\frac{p_{\mathrm{CTX}}(r\mid s,\bar{u},\mathcal{E})}{p_{\mathrm{CTX}}(r'\mid s,\bar{u},\mathcal{E})}=\frac{A_t(r)-A_t(r')}{\tau}.
	\label{eq:sccp_odds}
\end{equation}
SCCP expresses interaction context through relative candidate support rather than acting as a grounding model. By organizing events through relations to the target speaker, it prevents third-party activity from accumulating as support for unrelated candidates. Normalization places clips with different event counts on the same candidate simplex, allowing construction across datasets and backbones while retaining specificity to each speaker, task, and interaction history. SCCP therefore provides a structured, data-dependent context potential rather than a fixed identity bias, while SRI learns its task-specific influence on the VLM decision.

\subsection{Sensitivity-Guided Referential Integration}
\label{sec:sri}
SRI incorporates the normalized SCCP potential into the trainable grounding decision. We parameterize the task sensitivity as $\gamma_t=\operatorname{softplus}(\eta_t)\geq0$, which allows the model to calibrate contextual support without reversing its candidate ordering. The resulting distribution is
\begin{equation}
	p_{\mathrm{GRICE}}(r)=\frac{1}{Z}p_{\mathrm{VLM}}(r\mid v,u)p_{\mathrm{CTX}}(r\mid s,\bar{u},\mathcal{E})^{\gamma_t},
	\label{eq:sri}
\end{equation}
where $Z$ normalizes over $r\in\mathcal{R}$. In log-space, SRI adds a task-scaled contextual correction to the VLM scores. Its effect on two candidates is
\begin{equation}
	\begin{aligned}
		\log\frac{p_{\mathrm{GRICE}}(r)}{p_{\mathrm{GRICE}}(r')}={}&\log\frac{p_{\mathrm{VLM}}(r\mid v,u)}{p_{\mathrm{VLM}}(r'\mid v,u)}\\
		&+\gamma_t\log\frac{p_{\mathrm{CTX}}(r\mid s,\bar{u},\mathcal{E})}{p_{\mathrm{CTX}}(r'\mid s,\bar{u},\mathcal{E})}.
	\end{aligned}
	\label{eq:sri_odds}
\end{equation}
Motivated by the distinction between a shared integration rule and source-specific sensitivity~\cite{bohn2021young}, SRI applies a common candidate-space rule while learning task-specific reliance on context. GRICE extends this principle to dynamic multiparty video by constructing contextual support from temporally distributed interactions and scaling its contribution with $\gamma_t$. With the SCCP scale and temperature fixed, $\gamma_t$ calibrates task-specific contextual influence; a uniform potential has no effect, while $\gamma_t\rightarrow0$ recovers VLM-only grounding. We jointly optimize the VLM parameters $\phi$ and sensitivity parameter $\eta_t$, with $\gamma_t=\operatorname{softplus}(\eta_t)$:
\begin{equation}
	\mathcal{L}=-\log p_{\mathrm{GRICE}}(y;\phi,\gamma_t)+\lambda_{\gamma}\gamma_t^2,
	\label{eq:sri_loss}
\end{equation}
where $y$ is the ground-truth participant and $\phi$ is instantiated with LoRA~\cite{hu2022lora}. We initialize $\eta_t=-4$ for a near-neutral contextual contribution and set $\lambda_{\gamma}=10^{-4}$ throughout. Joint optimization learns contextual sensitivity relative to the evolving VLM scores rather than as a post-hoc adjustment. Thus, agreement can strengthen candidate margins, while disagreement is handled through an explicit, task-dependent correction in candidate log-odds.

\section{Experiments}

\begin{table*}[t]
	\centering
	\resizebox{0.95\textwidth}{!}{
		\begin{tabular}{llccccccccccccc}
			\toprule
			\multirow{3}{*}{\textbf{Model}} & 
			& \multicolumn{6}{c}{\textbf{MMSI}}
			& \multicolumn{6}{c}{\textbf{OnlineMMSI}} & \multirow{3}{*}{\textbf{Avg.}} \\
			\cmidrule(lr){3-8} \cmidrule(lr){9-14} & 
			& \multicolumn{2}{c}{\textbf{STI}}
			& \multicolumn{2}{c}{\textbf{PCR}}
			& \multicolumn{2}{c}{\textbf{MPP}}
			& \multicolumn{2}{c}{\textbf{STI}}
			& \multicolumn{2}{c}{\textbf{PCR}}
			& \multicolumn{2}{c}{\textbf{MPP}} & \\
			\cmidrule(lr){3-4} \cmidrule(lr){5-6} \cmidrule(lr){7-8}
			\cmidrule(lr){9-10} \cmidrule(lr){11-12} \cmidrule(lr){13-14} & 
			& \textbf{Ytb} & \textbf{Ego}
			& \textbf{Ytb} & \textbf{Ego}
			& \textbf{Ytb} & \textbf{Ego}
			& \textbf{Ytb} & \textbf{Ego}
			& \textbf{Ytb} & \textbf{Ego}
			& \textbf{Ytb} & \textbf{Ego} & \\
			\midrule
			\multicolumn{2}{l}{GPT-5.5 (Zero-shot)} & 69.3 & 72.2 & 49.9 & 54.5 & 57.2 & 32.1 & 64.1 & 62.9 & 54.3 & 54.5 & 55.1 & 44.7 & 55.9 \\
			\multicolumn{2}{l}{Gemini-3.5 (Zero-shot)} & 74.6 & 72.7 & 45.9 & 57.1 & 60.4 & 34.6 & 66.7 & 53.7 & 49.3 & 58.0 & 51.6 & 42.1 & 55.6 \\
			\midrule
			\multirow{3}{*}{Qwen3-VL} & Vanilla & 75.4 & 70.5 & 74.8 & 54.5 & 62.4 & 48.7 & 66.7 & 62.3 & 74.8 & 60.7 & 53.9 & 40.8 & 62.1\\
			& Li et al.* & 75.6 & 71.0 & 75.0 & 55.4 & 63.2 & 50.0 & 67.5 & 64.6 & 76.9 & 63.4 & 54.2 & 43.4 & 63.4 \\
			\rowcolor{gray!15}\cellcolor{white} & \textbf{Ours} & \textbf{76.8} & \textbf{72.7} & \textbf{77.2} & \textbf{58.0} & \textbf{66.3} & \textbf{52.6} & \textbf{68.6} & \textbf{65.7} & \textbf{77.8} & \textbf{67.0} & \textbf{55.4} & \textbf{48.7} & \textbf{65.6} \\
			\midrule
			\multirow{3}{*}{LLaVA-OneVision-2} & Vanilla & 76.6 & 72.2 & 73.2 & 51.8 & 61.1 & 44.9 & 66.3 & 65.1 & 71.7 & 53.6 & 50.8 & 38.2 & 60.5 \\
			& Li et al.* & 76.9 & 72.7 & 74.6 & 52.7 & 61.7 & 46.2 & 66.9 & 65.7 & 71.9 & 56.3 & 51.0 & 39.5 & 61.3 \\
			\rowcolor{gray!15}\cellcolor{white} & \textbf{Ours} & \textbf{77.9} & \textbf{75.0} & \textbf{76.3} & \textbf{53.6} & \textbf{63.6} & \textbf{50.0} & \textbf{68.1} & \textbf{67.4} & \textbf{75.3} & \textbf{63.4} & \textbf{51.4} & \textbf{43.4} & \textbf{63.8} \\
			\midrule
			\multirow{3}{*}{GLM-4.6V-Flash} & Vanilla & 72.2 & 71.0 & 72.3 & 52.7 & 60.3 & 41.0 & 66.9 & 64.0 & 72.5 & 58.0 & 50.1 & 39.5 & 60.0 \\
			& Li et al.* & 73.1 & 72.2 & 72.8 & 53.6 & 60.8 & 44.9 & 67.5 & 65.1 & 73.0 & 61.6 & 50.9 & 40.8 & 61.4 \\
			\rowcolor{gray!15}\cellcolor{white} & \textbf{Ours} & \textbf{75.9} & \textbf{73.3} & \textbf{74.2} & \textbf{56.3} & \textbf{62.1} & \textbf{48.7} & \textbf{68.9} & \textbf{67.4} & \textbf{74.6} & \textbf{67.0} & \textbf{52.5} & \textbf{43.4} & \textbf{63.7} \\
			\bottomrule
		\end{tabular}
	}
	\caption{Consistent improvements across VLMs on MMSI and OnlineMMSI (\%). Results are reported for STI, PCR, and MPP on the YouTube (Ytb) and Ego4D (Ego) subsets. * denotes an official-code reproduction.}
	\label{tab:mmsi_onlinemmsi_results}
\end{table*}

\begin{table}[t]
	\centering
	\resizebox{0.95\columnwidth}{!}{
		\begin{tabular}{lcccc}
			\toprule
			\multirow{2}{*}{\textbf{Model}} & \multicolumn{4}{c}{\textbf{MMSI}} \\
			\cmidrule(lr){2-5} & \textbf{STI} & \textbf{PCR} & \textbf{MPP} & \textbf{Avg.} \\
			\midrule
			Li et al. (TMLR'26) & 66.5 & 76.2 & 63.5 & 68.7 \\
			Ouyang et al. (CVPR'26) & 68.5 & 78.6 & 66.0 & 71.0 \\
			\rowcolor{gray!15} \textbf{Ours} & \textbf{70.5} & \textbf{79.3} & \textbf{67.3} & \textbf{72.4} \\
			\midrule
			\multirow{2}{*}{\textbf{Model}} & \multicolumn{4}{c}{\textbf{OnlineMMSI}} \\
			\cmidrule(lr){2-5} & \textbf{STI} & \textbf{PCR} & \textbf{MPP} & \textbf{Avg.} \\
			\midrule
			Li et al. (TMLR'26) & 64.8 & 72.9 & 49.4 & 62.4 \\
			Ouyang et al. (CVPR'26) & 62.4 & 78.2 & 53.1 & 64.6 \\
			\rowcolor{gray!15} \textbf{Ours} & \textbf{65.7} & \textbf{78.4} & \textbf{54.8} & \textbf{66.3} \\
			\bottomrule
		\end{tabular}
	}
	\caption{Comparison under prior-work Qwen2.5-VL settings on the YouTube subsets~(\%). Prior results are taken from the original papers.}
	\label{tab:compare}
\end{table}

\subsection{Datasets}

\subsubsection{MMSI.}
MMSI~\cite{Lee_2024_CVPR} is a controlled benchmark for participant grounding in multimodal social interactions from social deduction games~\cite{lai-etal-2023-werewolf}. It evaluates STI, PCR, and MPP on YouTube and Ego4D~\cite{Grauman_2022_CVPR} videos. The YouTube subset contains 151 videos totaling 14.8 hours and 20,832 transcribed utterances. The Ego4D subset contains 101 videos totaling 7.3 hours and 5,815 utterances, with 83 third-person videos containing visually identifiable participants used for task annotation.

\subsubsection{OnlineMMSI.}
OnlineMMSI~\cite{li2026towards} extends the same tasks and data sources to causal online participant grounding. It removes all video and transcript content after the target query, requiring models to ground the target participant using only information available up to that point.

\subsection{Backbones}
We evaluate GRICE on three representative VLMs: Qwen3-VL-8B~\cite{bai2025qwen3vltechnicalreport}, LLaVA-OneVision-2~\cite{an2026llavaonevision2nextgenerationperceptualintelligence}, and GLM-4.6V-Flash-9B~\cite{vteam2026glm45vglm41vthinkingversatilemultimodal}. Their different architectures and video-processing protocols allow us to assess GRICE across diverse VLM families.

\subsection{Evaluation}
Following~\cite{Lee_2024_CVPR,li2026towards}, we report participant prediction accuracy on both MMSI and OnlineMMSI.

\subsection{Implementation Details}
We use RetinaFace~\cite{Deng_2020_CVPR} for face detection and Gaze-LLE~\cite{Ryan_2025_CVPR} to extract gaze relations. All videos are resized to $320\times192$ for efficiency. Following~\cite{li2026towards}, Qwen3-VL processes videos at 1 FPS, while LLaVA-OneVision-2 and GLM-4.6V-Flash use 8 uniformly sampled frames. We fine-tune each backbone with LoRA~\cite{hu2022lora} for 3 epochs, using rank 16 in all experiments except the Qwen2.5-VL comparison, where rank 128 matches the prior-work setting~\cite{Ouyang_2026_CVPR}. Models are optimized using AdamW with a learning rate of $1\times10^{-4}$ and a cosine schedule with warmup. Training is conducted on a single NVIDIA A100 GPU with 40 GB memory. Following~\cite{Ouyang_2026_CVPR}, trainable-model results are averaged over three independent runs.

\subsection{Consistent Improvements across VLMs}
We evaluate GRICE with three recent VLM backbones in 36 settings spanning two benchmark protocols, three tasks, and two data sources. As shown in Tab.~\ref{tab:mmsi_onlinemmsi_results}, GRICE outperforms its matched vanilla backbone in every setting, raising average accuracy by at least 3.3 percentage points across Qwen3-VL, LLaVA-OneVision-2, and GLM-4.6V-Flash. It also surpasses~\cite{li2026towards}, reproduced using the official code, by 2.2\%, 2.5\%, and 2.3\%. A matched-backbone reproduction of~\cite{Ouyang_2026_CVPR} is not reported because the accompanying repository does not provide executable method code at the time of writing. GPT-5.5~\cite{gpt_5_5} and Gemini-3.5 Flash~\cite{gemini_3_5} are shown only as zero-shot reference points. These paired comparisons demonstrate that GRICE's gains persist across the tested model families, protocols, and data sources rather than depending on a particular VLM.

\subsection{Comparison with Prior MMSI Methods}
We additionally evaluate GRICE under the Qwen2.5-VL~\cite{bai2025qwen25vltechnicalreport} setting adopted by prior MMSI methods~\cite{li2026towards,Ouyang_2026_CVPR}. Tab.~\ref{tab:compare} reports the results directly from the original papers, with Ouyang et al. included through their published values only. Under this shared setting, GRICE achieves the best reported accuracy for every task and the highest average on both MMSI and OnlineMMSI. This comparison establishes the best reported performance under the prior-work setting, while the matched-backbone study above provides controlled evidence that GRICE generalizes across VLM families.

\begin{figure*}[t]
	\centering
	\includegraphics[width=0.95\textwidth]{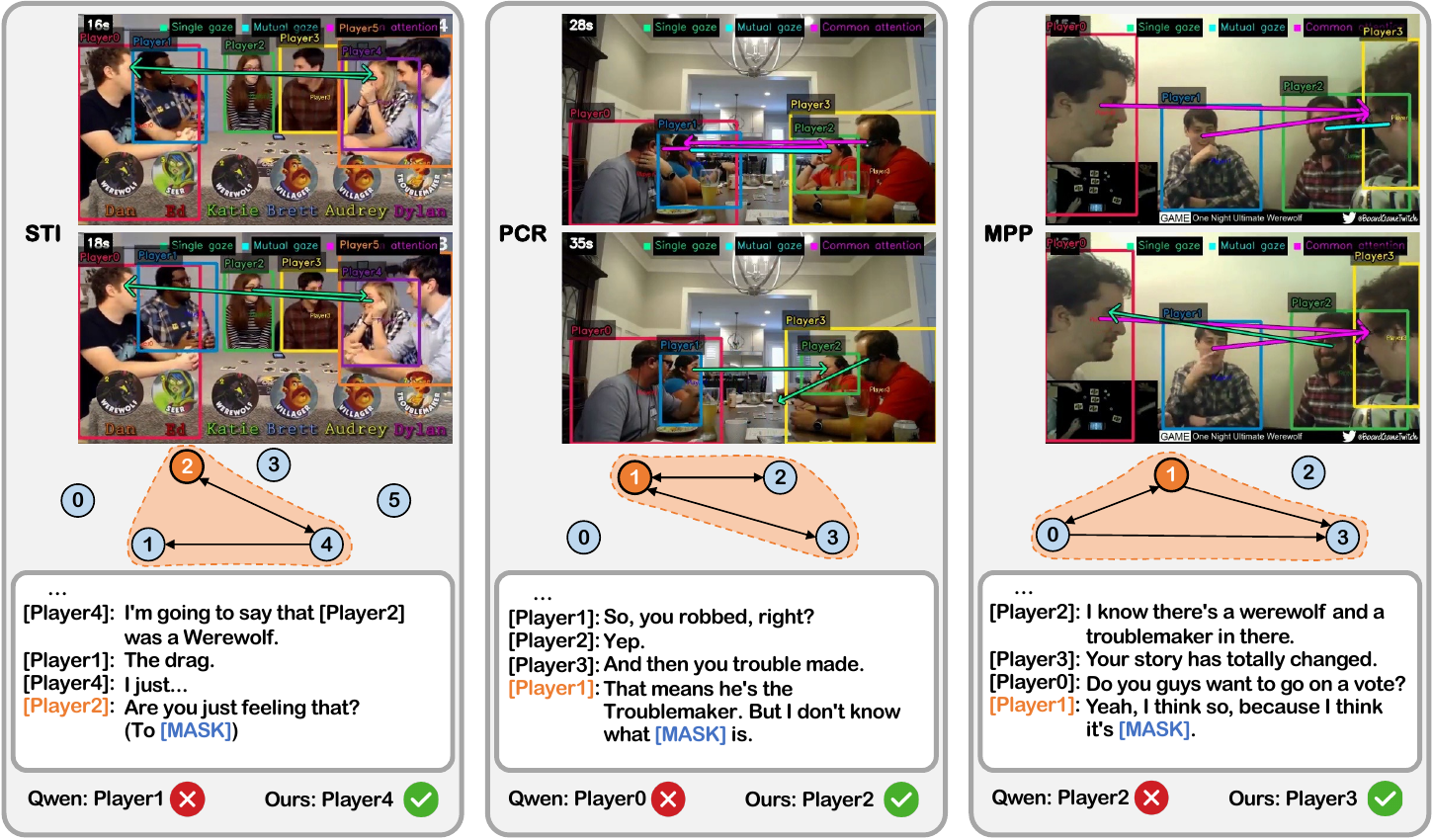}
	\caption{Qualitative comparison across STI, PCR, and MPP. Colored arrows show observed interaction relations, the orange node marks the target speaker, and shading highlights the relations retained by SCCP. SRI integrates the resulting context potential with VLM candidate support.}
	\label{fig:vis}
\end{figure*}

\subsection{Qualitative Visualization}
Fig.~\ref{fig:vis} presents representative STI, PCR, and MPP cases in which GRICE corrects erroneous VLM predictions. In each example, the target utterance does not uniquely identify the participant, leaving multiple candidates plausible. For STI, the baseline selects Player1, whereas recent speaker-related interactions give Player4 stronger SCCP support. SRI integrates the resulting context potential with VLM candidate support to recover the correct addressee. In PCR, reciprocal engagement and shared attention favor Player2, the correct referent, over the baseline prediction of Player0. For MPP, both Player2 and Player3 remain linguistically plausible, but the speaker-centered interaction structure favors Player3. Together, these cases illustrate how SCCP reshapes relative candidate support from structured interaction context without treating individual events as direct answers, while SRI performs task-calibrated integration with VLM support in the shared candidate space.

\begin{table}[t]
	\centering
	\resizebox{0.95\linewidth}{!}{
		\begin{tabular}{l|ccc|ccc|c}
			\toprule
			\multirow{2}{*}{\textbf{Method}} & \multicolumn{3}{c|}{\textbf{Components}} & \multirow{2}{*}{\textbf{STI}} & \multirow{2}{*}{\textbf{PCR}} & \multirow{2}{*}{\textbf{MPP}} & \multirow{2}{*}{\textbf{Avg.}} \\
			\cmidrule(lr){2-4}
			& Gaze & SCCP & SRI & & & & \\
			\midrule
			Baseline & \xmark & \xmark & \xmark & 66.7 & 74.8 & 53.9 & 65.1 \\
			w/ gaze & \checkmark & \xmark & \xmark & 66.7 & 75.0 & 53.6 & 65.1 \\
			\midrule
			w/ SCCP & \checkmark & \checkmark & \xmark & 67.8 & 76.9 & 54.2 & 66.3 \\
			\rowcolor{gray!15} \textbf{Ours} & \checkmark & \checkmark & \checkmark & \textbf{68.6} & \textbf{77.8} & \textbf{55.4} & \textbf{67.3} \\
			\bottomrule
		\end{tabular}
	}
	\caption{Component ablation of GRICE on the YouTube subset of OnlineMMSI~(\%).}
	\label{tab:ablation_youtube}
\end{table}

\subsection{Ablation Study}
We evaluate the contributions of gaze cues, SCCP, and SRI on OnlineMMSI-YouTube in Tab.~\ref{tab:ablation_youtube}. All variants use the same gaze-aware prompt, and ``w/ gaze'' differs from the baseline only by overlaying detected gaze directions on the input video. The baseline and ``w/ gaze'' both obtain an average of 65.1\%. ``w/ SCCP'' instead maps the same underlying observations to a normalized speaker-centered context potential and combines it with VLM support using a fixed, task-independent sensitivity, raising the average to 66.3\%. Full GRICE replaces this fixed calibration with task-specific sensitivities learned jointly with VLM adaptation and reaches 67.3\%. This progression separates direct access to gaze cues from structured candidate-space context modeling and learned task calibration, showing that the gains cannot be explained by visual augmentation alone.

\begin{table}[t]
	\centering
	\resizebox{0.95\linewidth}{!}{
		\begin{tabular}{lcccc}
			\toprule
			\multirow{2}{*}{\textbf{Task}}
			& \multicolumn{2}{c}{\textbf{Accuracy Gain (pp)}}
			& \multirow{2}{*}{\textbf{Corr./Regr.}}
			& \multirow{2}{*}{\textbf{Novel}} \\
			\cmidrule(lr){2-3}
			& \textbf{Full}
			& \textbf{Disagreement}
			& \textbf{Ratio}
			& \textbf{Corr. (\%)} \\
			\midrule
			STI & +3.4 & +7.2  & 1.5:1 & 58.9 \\
			PCR & +6.3 & +4.1  & 1.7:1 & 70.6 \\
			MPP & +7.9 & +10.3 & 3.0:1 & 55.6 \\
			\midrule
			\rowcolor{gray!15} \textbf{Overall}
			& \textbf{+5.9}
			& \textbf{+7.2}
			& \textbf{1.8:1}
			& \textbf{62.8} \\
			\bottomrule
		\end{tabular}
	}
	\caption{Prediction-revision analysis of GRICE. Full and Disagreement report gains on all samples and cases where VLM and SCCP rankings disagree. Corr./Regr. compares corrected and introduced errors, while Novel Corr. counts corrections where neither component ranks the ground truth first. Overall uses averaged gains and pooled correction statistics.}
	\label{tab:conflict_analysis}
\end{table}

\begin{figure}[t]
	\centering
	\includegraphics[width=0.9\columnwidth]{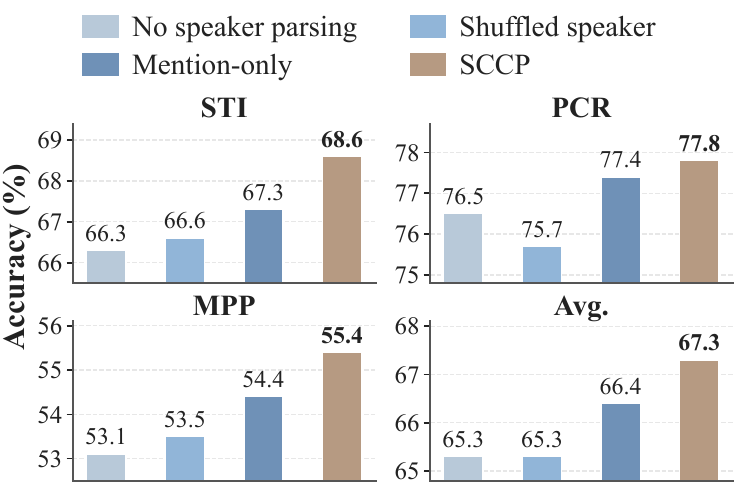}
	\caption{Effect of speaker-centered context construction.}
	\label{fig:speaker}
\end{figure}

\subsection{Prediction-Revision Analysis}
Using Qwen3-VL on OnlineMMSI-Ego4D, Tab.~\ref{tab:conflict_analysis} examines how GRICE revises baseline decisions. SCCP is not a stand-alone predictor, as its top-ranked candidate only defines the disagreement subset, while every GRICE prediction is produced by SRI. Full and Disagreement report accuracy gains in percentage points on the full set and on cases where VLM and SCCP rankings differ. Corr./Regr. compares corrected baseline errors with introduced errors, while Novel Corr. denotes corrections where neither component ranks the ground truth first. GRICE improves average accuracy by 5.9 percentage points overall and 7.2 percentage points on the disagreement subset. Pooled across tasks, it yields 1.8 corrections per regression, and 62.8\% of the corrections are novel. These results show that SRI combines complementary support to recover answers favored by neither component alone. The Overall row reports macro-averaged accuracy gains and pooled correction statistics.

\subsection{Necessity of Speaker-Centering}
Speaker-centering is central to SCCP because the relevance of an interaction depends on whose utterance is being grounded. To isolate this design, we fix the VLM and integration mechanism and vary only the construction of contextual support. As shown in Fig.~\ref{fig:speaker} for OnlineMMSI-YouTube, removing speaker parsing or shuffling speaker identities lowers average accuracy from 67.3\% to 65.3\%. Interaction cues alone therefore do not explain the gain; their value depends on anchoring candidate relations to the correct target speaker. The mention-only variant reaches 66.4\%, showing that explicit mentions provide useful local support but do not explicitly encode implicit addressee and attention relations expressed through interaction behavior. Combining mentions with speaker-related relations performs best across all tasks. These results support constructing context relative to the target speaker before integration through SRI, rather than global aggregation or treating interactions as direct answer cues.

\subsection{Effect of Context Construction}
Tab.~\ref{tab:context_construction} compares context constructions under the same VLM and SRI setup. Uniform event weighting preserves speaker-centered selection and normalization but treats retained interactions equally, achieving 64.3\%. Mention-only and relation-only variants reach 66.4\% and 66.5\%, confirming complementary support. Global aggregation achieves 65.3\%, indicating that speaker-unrelated interactions add less relevant evidence. Full SCCP combines mentions, task-conditioned relation compatibility, and event-quality weighting, consistently performing best across all three tasks. These gains therefore stem from structured speaker-relative candidate support rather than additional cues alone.

\begin{table}[t]
	\centering
	\resizebox{0.95\linewidth}{!}{
		\begin{tabular}{lcccc}
			\toprule
			\textbf{Method} & \textbf{STI} & \textbf{PCR} & \textbf{MPP} & \textbf{Avg.} \\ 
			\midrule Uniform event weighting & 66.4 & 73.6 & 52.9 & 64.3 \\
			Mention-only context & 67.3 & 77.4 & 54.4 & 66.4 \\
			Global context & 66.3 & 76.5 & 53.1 & 65.3 \\
			Relation-only context & 68.2 & 77.1 & 54.2 & 66.5 \\
			\rowcolor{gray!15} \textbf{SCCP} & \textbf{68.6} & \textbf{77.8} & \textbf{55.4} & \textbf{67.3} \\
			\bottomrule
		\end{tabular}
	}
	\caption{Effect of context construction~(\%).}
	\label{tab:context_construction}
\end{table}

\subsection{Effect of Context Integration}
Tab.~\ref{tab:fusion} compares alternative integrations of the context potential with VLM candidate support. Context alone performs far below the VLM, confirming that SCCP is not a stand-alone predictor. Adding raw context probabilities to VLM logits yields only a marginal gain and slightly degrades MPP, indicating limited and inconsistent benefits without calibration. Fixed log-linear integration uses a shared sensitivity and improves average accuracy from 65.1\% to 66.3\%. By jointly learning task-specific sensitivities with VLM adaptation, SRI reaches 67.3\% and outperforms fixed integration by 0.8\%, 0.9\%, and 1.2\% on STI, PCR, and MPP, respectively. These results attribute the gains to task-calibrated candidate-space integration rather than the context potential alone.

\begin{table}[t]
	\centering
	\resizebox{0.95\linewidth}{!}{
		\begin{tabular}{lcccc}
			\toprule
			\textbf{Method} & \textbf{STI} & \textbf{PCR} & \textbf{MPP} & \textbf{Avg.} \\
			\midrule
			VLM logits only & 66.7 & 74.8 & 53.9 & 65.1 \\
			Context potential only & 34.8 & 34.4 & 28.0 & 32.4 \\
			Context-augmented logits & 66.9 & 76.3 & 53.5 & 65.6 \\
			Fixed log-linear integration & 67.8 & 76.9 & 54.2 & 66.3 \\
			\rowcolor{gray!15} \textbf{SRI} & \textbf{68.6} & \textbf{77.8} & \textbf{55.4} & \textbf{67.3} \\
			\bottomrule
		\end{tabular}
	}
	\caption{Comparison of VLM candidate support and context integration strategies~(\%).}
	\label{tab:fusion}
\end{table}

\section{Conclusion}
We study how speaker-related interaction context should be represented and integrated for participant grounding in dynamic multiparty video. Our key insight is that VLM support and interaction context can play distinct functional roles in the same candidate-level decision, even when based on overlapping observations. GRICE realizes this through SCCP, which constructs a normalized speaker-centered context potential from noisy, temporally distributed interactions, and SRI, which learns task-specific sensitivity to calibrate its influence on VLM support. Across MMSI and OnlineMMSI, GRICE improves its matched backbone in all 36 settings. Controlled analyses attribute these gains to speaker-centering, structured context construction, and task-calibrated integration rather than additional cues alone. These results support role-sensitive candidate-space integration within the MMSI benchmark family and motivate evaluation in broader multiparty settings.

\bibliography{aaai2027}


\end{document}